\documentclass[sigconf, nonacm, review=false]{acmart}

\usepackage{booktabs} 
\usepackage{graphicx}
\usepackage{multirow}
\usepackage{tikz}
\usepackage{pgfplots}
\usepgfplotslibrary{groupplots,statistics}
\pgfplotsset{compat=1.18}
\setcopyright{rightsretained}

\acmConference[ICVGIP2026]{17th Indian Conference on Computer Vision, Graphics and Image Processing}{December 21-25, 2026}{Kolkata, India}
\acmYear{2026}
\copyrightyear{2026}
\acmPrice{15.00}

\begin{document}
\title{Temporal Context for Robust Echocardiographic Key-Frame Segmentation}

\author{Abhinav Dhere}
\affiliation{%
  \institution{Siemens Healthineers}
  \streetaddress{Gold Hill Supreme Park 2, Electronics City Phase II}
  \city{Bengaluru}
  \state{Karnataka}
  \country{India}
  \postcode{560100}
}

\renewcommand{\shortauthors}{}

\begin{abstract}
Accurate left ventricular segmentation at end-diastole and end-systole is required for echocardiographic chamber quantification. Robustness to missing details at test time due to acquisition limitations is critical to clinical adoption of automatic segmentation of heart anatomy. In this work we investigate whether temporal context supports key-frame segmentation when target-frame visual information is weakened at inference. Using EchoNet-Dynamic dataset, we train target-only and temporal segmentation models on clean videos with three seeds. At test time, we apply centered $32\times32$ and $56\times56$ blackouts only to the annotated target frame while preserving neighboring frames. We compare temporal direction, context quantity, sampling stride, and temporal reasoning architectures. Target-only 2D U-Net and eight-context-frame bidirectional 2.5D U-Nets achieve similar Dice scores of 0.9155 and 0.9166, respectively on clean frames. However under the high-occlusion condition, their Dice scores drop to 0.2606 and 0.8689 respectively. At a fixed eight-frame budget, bidirectional context exceeds past-only and future-only context by 0.1971 and 0.1015 Dice, respectively. Increasing bidirectional context to sixteen frames yields 0.8949 Dice, while dense adjacent sampling outperforms sparse longer-span sampling. The channel-stacked 2.5D U-Net also retains higher Dice under high occlusion than ConvLSTM U-Net with greater throughput. These controlled experiments characterize temporal context as a source of redundant evidence for recovering weakened echocardiographic key frames and present a comparison of the ability of temporal context models to support segmentation when target frames are occluded.
\end{abstract}

%
%



\maketitle

\section{Introduction}
Echocardiography is routinely used to study cardiac structure and function. As an ultrasound acquisition, it is non-invasive, non-ionizing, relatively inexpensive, and capable of rapid acquisition with high temporal resolution~\cite{papolos2016us}. Left ventricular ejection fraction~(LVEF) is an important measure of cardiac function. It supports the diagnosis of cardiomyopathy, assessment before some chemotherapy regimens, and planning of cardiac device implantation~\cite{wood2014left,foley2012measuring}. LVEF is derived from the left ventricular~(LV) end-diastolic~(ED) and end-systolic~(ES) volumes. Accurate LV segmentation at these two phases is therefore a natural first step towards automated chamber quantification.

The acoustic physics involved in ultrasound acquisition can produce artifacts related to resolution, propagation path, attenuation, and acoustic shadowing~\cite{kremkau1986artifacts}. Image quality also depends on the acquisition window and operator skill, while low-resource settings may have limited access to expert operators~\cite{wiegers20192019}. A segmentation model may consequently encounter a key frame in which part of the ventricular cavity or boundary is weakly observed. Robustness to such missing visual evidence is important if automatic segmentation is to be used beyond carefully selected images.

Most LV segmentation systems are nevertheless evaluated on fully observed ED and ES frames. Under this setting, a strong spatial model can segment the target frame directly, and the additional value of temporal context may remain hidden. Neighboring echocardiographic frames contain correlated anatomy and motion. They may be redundant when the target is clear, but useful when target-frame information is unavailable. Clean-test accuracy alone does not establish whether a temporal model has learned to use this redundancy.

Previous work has demonstrated the value of temporal CNNs under domain shift~\cite{dhere2026comparison}, while several echocardiographic segmentation methods incorporate temporal information through recurrent units, spatiotemporal convolution, or temporal consistency~\cite{hu2022exploiting,chen2022fully,wu2023pkecho}. However, the specific temporal evidence required to compensate for a weakened target frame has not been systematically separated. Past-only, future-only, and bidirectional windows differ in the information available at prediction time; context quantity controls the amount of neighboring evidence; and sampling stride trades adjacent redundancy for a longer temporal span.

In this work, we study zero-shot temporal robustness under controlled target-frame information loss. All models are trained only on unoccluded echocardiograms. At test time, a centered region is blacked out in the annotated target frame while all contextual frames remain unchanged. The intervention is label-independent and is applied after resizing but before normalization. 

The main contributions of this work are:
\begin{itemize}
\item a paired evaluation protocol that isolates the ability of intact neighboring frames to support LV segmentation when visual evidence in the target frame is removed at inference;
\item a controlled comparison of past-only, future-only, and bidirectional context at a fixed eight-frame context budget;
\item an analysis of context quantity and temporal sampling policy, including the point at which additional context provides improvement; and
\item a comparison of spatial, channel-stacked temporal and recurrent models, together with phase-stratified and Grad-CAM diagnostics.
\end{itemize}

\section{Background}
U-Net and related encoder-decoder architectures established a strong basis for biomedical image segmentation~\cite{ronneberger2015unet}. Public echocardiography datasets subsequently enabled standardized LV segmentation at ED and ES. CAMUS provided a large public benchmark for 2D echocardiographic segmentation~\cite{leclerc2019deep}, while EchoNet-Dynamic introduced a large video dataset and demonstrated that temporal information supports automated cardiac assessment~\cite{ouyang2020video}. These developments motivated video-based segmentation methods in addition to target-frame models.

Temporal information has been incorporated into echocardiographic segmentation in several ways. Hu et al.~\cite{hu2022exploiting} compared a non-temporal U-Net with ConvLSTM variants and used pseudo-labels across the cardiac cycle. CLA-U-Net combined ConvLSTM processing with channel attention~\cite{lin2022cla}. Chen et al.~\cite{chen2022fully} used factorized R(2+1)D convolution and sliding temporal windows, while PKEcho-Net encoded inter-frame context across complete videos with semi-supervised consistency~\cite{wu2023pkecho}. SimLVSeg additionally used temporal masking during self-supervised pretraining~\cite{maani2024simlvseg}. These studies establish that temporal modeling is useful, but their main evaluations retain an observable target frame or alter the training procedure. They do not directly measure zero-shot compensation for target-only information loss after clean-only training.

Robustness evaluation addresses a related but distinct problem. Common-corruption benchmarks showed that clean accuracy does not fully characterize model behavior under degraded inputs~\cite{hendrycks2019benchmarking}. Systematic studies extended this observation to semantic segmentation~\cite{kamann2020benchmarking}, and medical segmentation work has considered scanner and protocol shifts through test-time adaptation~\cite{karani2021test}. Such protocols generally corrupt the complete image, change the acquisition distribution, or update the model at inference. In contrast, the present intervention modifies only the prediction frame in a video and leaves neighboring frames intact. This construction tests whether temporal context can substitute for missing target-frame evidence without retraining or adaptation.

Occlusion and randomized masking are also used for post-hoc model interpretation~\cite{petsiuk2018rise}. Our target blackout has a different role. It is applied uniformly across models as a behavioral stress test, not used to estimate a saliency map. Grad-CAM is retained as a secondary diagnostic of the spatial regions associated with each prediction~\cite{gradcam}. Attribution overlap is not treated as causal evidence because saliency quality and normalization can affect the resulting maps. The paired change in segmentation performance is the principal evidence of temporal reliance.

To our knowledge, prior echocardiographic segmentation studies have not jointly separated context direction, context quantity, and temporal sampling policy under a common clean-training and target-only corruption protocol. Our contribution is consequently experimental rather than architectural: we characterize which temporal evidence supports an annotated key frame when its own visual information is synthetically weakened.

\section{Dataset description}
We use EchoNet-Dynamic~\cite{ouyang2020video}, a public dataset containing 10,030 apical four-chamber echocardiography videos. The videos have variable duration and are distributed with a spatial resolution of $112\times112$ pixels. The dataset provides an official train, validation, and test partition. We retain the official dataset split throughout training, validation, and evaluation. This dataset also contains video-level measurements, including ejection fraction, end-systolic volume, and end-diastolic volume. These scalar labels are not used in the present study.

LV contours are provided for two frames in each annotated video. Each tracing row contains paired contour endpoints $(X_1,Y_1)$ and $(X_2,Y_2)$ for one frame. We join the endpoints into a closed contour and rasterize it to obtain a binary segmentation mask. 
The annotated frame indices define the target frames and the positions around which temporal windows are sampled; they are not supplied to the network as input features.

The test evaluation contains 2,552 annotated samples, corresponding to ED and ES targets from 1,276 videos. Each grayscale frame and its mask are resized to $112\times112$. Frames are normalized using a training-data mean of 0.1291 and standard deviation of 0.1964. No EF-based filtering or evaluation is performed.

As an implementation gate, new data and model paths were first checked on a small synthetic dataset of moving rectangles with EchoNet-compatible metadata. This synthetic dataset was used only for pipeline verification and is not included in the reported scientific comparisons.

\section{Methods}
\subsection{Task and temporal windows}
The task is binary LV segmentation at the annotated ED and ES target frames. A temporal window is represented by ordered offsets relative to the target index. The target frame is always included at offset zero. When a requested index lies outside a video, the nearest boundary frame is replicated and the event is recorded through a padding mask. Padding frequency is reported because one-sided and long-span windows encounter video boundaries at different rates.

The common reference configuration uses four adjacent frames before and after the target, with offsets $[-4,-3,-2,-1,0,1,2,3,4]$. It therefore contains eight contextual frames and nine total input frames. Except for the intended experimental factor, preprocessing, supervision, training schedule, split, and evaluation procedure are held fixed.

\subsection{Direction A - temporal direction of context}
This experiment studies how a fixed context budget is allocated in time. Past-only and future-only configurations use eight contextual frames on one side of the target, while the bidirectional reference uses four frames on each side. All three configurations therefore contain nine input frames. The comparison quantifies the practical value of non-causal evidence. Past-only context is compatible with online prediction, whereas future-only and bidirectional context require delayed, cine-loop, or offline processing. The one-sided windows reach a maximum lag of eight frames, compared with four frames per side for the bidirectional window; the experiment is therefore interpreted as a context-allocation policy rather than a pure direction-only causal effect.

\subsection{Direction B - number of context frames}
Here the variable factor is the number of adjacent contextual frames. We use $K\in\{0,1,2,4,8\}$ frames on each side of the target. The corresponding total context budgets are 0, 2, 4, 8, and 16 frames, and the total input sizes are $2K+1\in\{1,3,5,9,17\}$. The $K=0$ configuration is the target-only 2D U-Net baseline; all other configurations use bidirectional channel-stacked 2.5D U-Nets at stride one. This experiment tests whether robustness increases monotonically with context and whether it saturates at a practical window size.

\subsection{Direction C - sampling of frames}
The temporal stride is varied to adjust temporal spread while keeping the context budget fixed at eight frames. We consider $S\in\{1,2,3,5\}$ with four frames on each side, giving maximum lags of 4, 8, 12, and 20 frames. Increasing stride simultaneously reduces sampling density and extends temporal span. The comparison therefore evaluates a sampling policy and does not isolate density from temporal extent.

\subsection{Direction D - temporal reasoning level}
There are multiple ways to combine temporal evidence. The 2D U-Net receives only the target frame. Adapting the 2.5D medical-segmentation principle~\cite{prasoon2013deep}, our 2.5D U-Net stacks the ordered nine-frame window along the channel dimension and applies 2D convolution. This is the common model for Directions A--C. The ConvLSTM U-Net applies a shared encoder to each frame, propagates a convolutional hidden state~\cite{shi2015convolutional} through the ordered sequence, and decodes the hidden representation together with skip features at the target position. ConvLSTM-based U-Net segmentation has direct precedent in echocardiography~\cite{lin2022cla}.
All temporal architectures predict only the target-frame mask and use the same nine-frame bidirectional reference window. The comparison is intended to assess temporal reasoning families under a common task, not to propose a new architecture.

\subsection{Training protocol}
All models are trained exclusively on clean EchoNet-Dynamic inputs using seeds 42, 43, and 44. We optimize a soft Dice loss with Adam optimizer for 40 epochs, using a learning rate of $10^{-4}$ and weight decay of $10^{-2}$. A cosine-annealing schedule is applied once per epoch. Training uses a batch size of 64 and mixed-precision computation on one GPU. The checkpoint with the highest validation score is retained, where validation score is the unweighted mean of ED and ES Dice. No blackout, masking, or other target corruption is used during training. For a fair comparison, models trained for all experiments followed the same training protocol.

\subsection{Target-frame robustness protocol}
Robustness is evaluated using frozen clean-trained checkpoints. Three conditions are applied to the same official test identities: no occlusion, mild occlusion, and high occlusion. Mild occlusion fills rows and columns $[40,72)$ of the $112\times112$ target frame with raw intensity zero, producing a $32\times32$ central blackout. High occlusion, the primary condition, fills rows and columns $[28,84)$, producing a $56\times56$ blackout. Corruption is applied after resizing and before normalization. Only the target frame is modified; every contextual frame and the ground-truth mask remain unchanged. This protocol withholds target-frame evidence in a deterministic and label-independent manner. 

\subsection{Evaluation and statistical analysis}
Predicted probabilities are thresholded at 0.5. We report sample-wise Dice as the primary segmentation metric, with intersection over union and average symmetric surface distance~(ASSD) as secondary metrics. ASSD is measured in pixels on the resized grid. It is undefined when exactly one of the prediction and reference masks is empty; such cases are excluded from ASSD means and the number of finite pairs is reported.

For model $m$, sample $i$, and corruption condition $s$, the primary degradation outcome is
\begin{equation}
\Delta D_{i,m,s}=D_{i,m}^{\mathrm{clean}}-D_{i,m}^{s}.
\end{equation}
Tables report the mean and sample standard deviation across the three training seeds. 
Throughput is measured with batch size one on the evaluation device after 20 warm-up forwards and over 100 measured forwards, and is reported as samples per second.

\subsection{Attribution analysis}
Grad-CAM is computed from the final feature map before the prediction head. Attribution maps are resized bilinearly to the mask resolution and normalized independently to $[0,1]$. We compute hard Dice overlap between the ground-truth LV mask and the attribution region thresholded at 0.5. Attribution is treated as a secondary diagnostic because overlap depends on the attribution method, normalization, and threshold. The qualitative comparison uses fixed manifest identities and transparent overlays to contrast the target-only and bidirectional predictions under high occlusion.

\section{Experiments and Results}

\begin{figure*}[h]
\centering
\includegraphics[width=\textwidth]{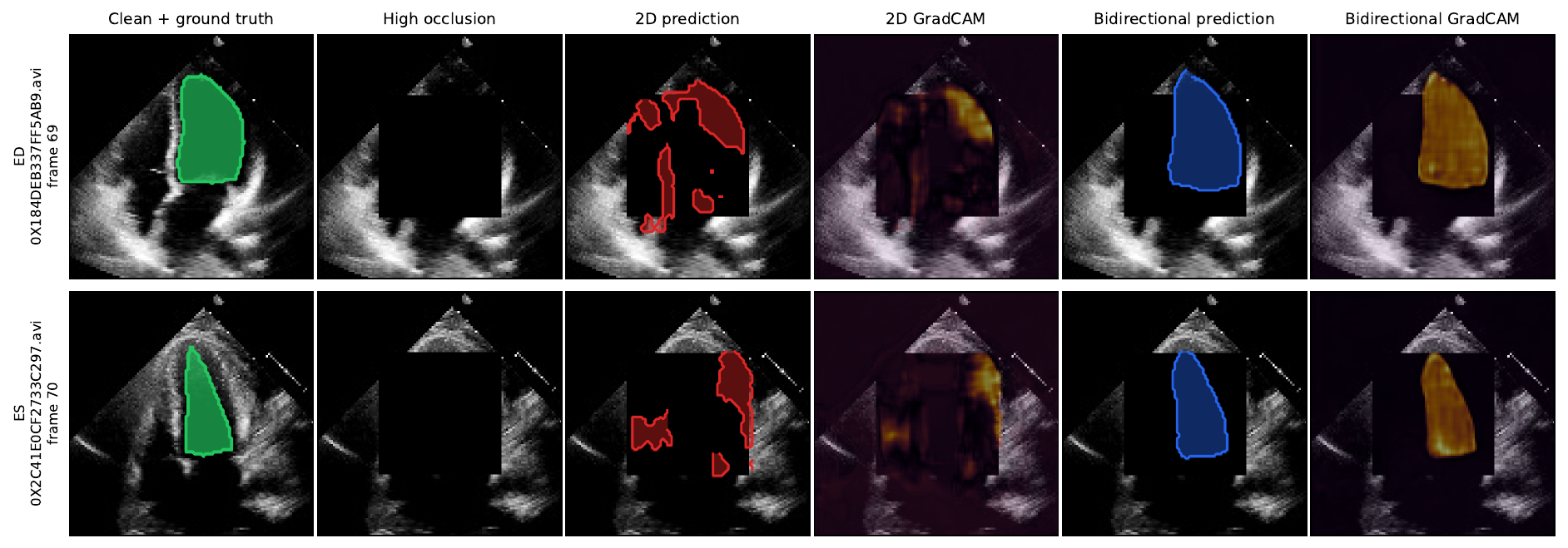}
\caption{Prediction and saliency comparison under high target-frame occlusion for one ED case and one ES case.}
\label{fig:qualitative_b00_vs_ref}
\end{figure*}

Fig.~\ref{fig:qualitative_b00_vs_ref} shows the prediction and saliency comparison during high occlusion for key frames at ED (top row) and ES (bottom row). The first column shows the manually annotated LV mask overlaid on the clean image. The remaining columns show the occluded frame, predictions, and Grad-CAM overlays for the 2D U-Net and the bidirectional 2.5D U-Net with $K=4$. In both examples, the target-only model produces an incorrect contour, whereas the bidirectional model recovers a compact prediction close to the annotated LV region. Its attribution is also concentrated within the recovered ventricular region. These examples illustrate the behavior measured over the full test set, but are not used as quantitative evidence.

Table~\ref{tab:direction} presents the results for variations in direction of context. All three policies have clean Dice between 0.9164 and 0.9167. Under high occlusion, Dice decreases to $0.6719\pm0.0911$ with past-only context and $0.7675\pm0.0018$ with future-only context, while bidirectional context retains $0.8689\pm0.0224$. The corresponding Dice drops are $0.2448\pm0.0906$, $0.1489\pm0.0027$, and $0.0476\pm0.0223$, respectively. Bidirectional context also gives the lowest ASSD at $1.96\pm0.52$ pixels. At the same total budget of eight context frames, splitting the budget across past and future frames improves high-occlusion Dice by 0.1971 over past-only allocation and by 0.1015 over future-only allocation.

\begin{table*}[h]
\centering
\caption{Effect of context allocation at a fixed budget of eight contextual frames across seeds 42, 43, and 44. All models were trained on clean data. }
\label{tab:direction}
\small
\setlength{\tabcolsep}{4.5pt}
\resizebox{\textwidth}{!}{%
\begin{tabular}{lcccccccc}
\toprule
\multirow{2}{*}{Policy} & \multirow{2}{*}{Past/future} & \multirow{2}{*}{Max. lag} & \multicolumn{3}{c}{Dice} & \multirow{2}{*}{Dice drop} & \multirow{2}{*}{ASSD (px; $n$)} & \multirow{2}{*}{Padding (\%)} \\
\cmidrule(lr){4-6}
& & & Clean keyframe & Mild occlusion & High occlusion & $\Delta$(HO, NO) & & \\
\midrule
Past only & $8/0$ & $8/0$ & \textbf{$0.9167 \pm 0.0005$} & $0.8594 \pm 0.0182$ & $0.6719 \pm 0.0911$ & $0.2448 \pm 0.0906$ & $4.35 \pm 1.15$; 7593 & 2.91 \\
Future only & $0/8$ & $0/8$ & $0.9164 \pm 0.0009$ & $0.8789 \pm 0.0091$ & $0.7675 \pm 0.0018$ & $0.1489 \pm 0.0027$ & $3.39 \pm 0.20$; 7654 & 0.08 \\
Bidirectional & $4/4$ & $4/4$ & $0.9166 \pm 0.0004$ & \textbf{$0.9042 \pm 0.0040$} & \textbf{$0.8689 \pm 0.0224$} & \textbf{$0.0476 \pm 0.0223$} & \textbf{$1.96 \pm 0.52$; 7647} & 1.10 \\
\bottomrule
\end{tabular}
}
\end{table*}

\begin{figure}[h]
\centering
\includegraphics[width=\columnwidth]{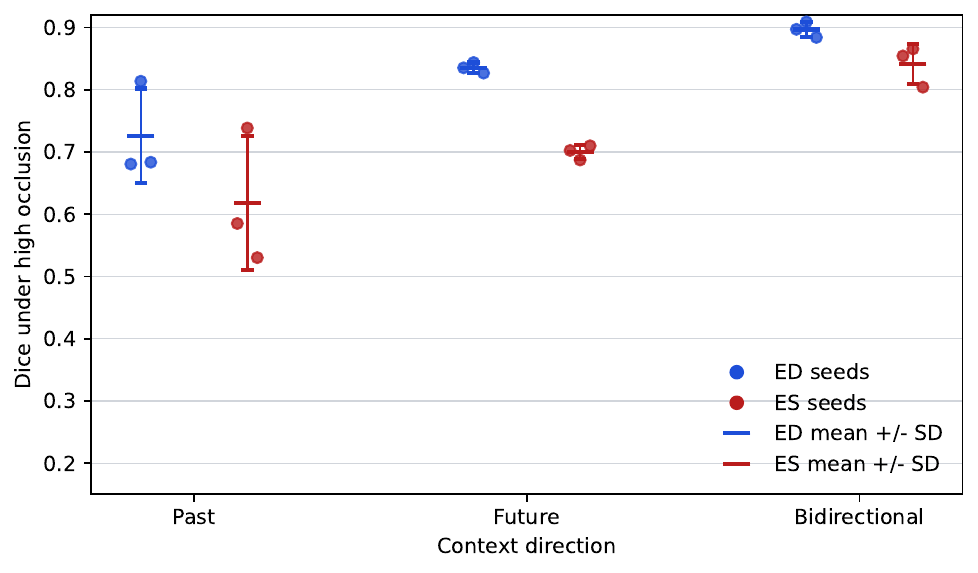}
\caption{ED and ES Dice under high target-frame occlusion for past-only, future-only, and bidirectional context. Points denote seeds 42, 43, and 44; bars show mean $\pm$ standard deviation.}
\label{fig:phase_direction}
\end{figure}

Fig.~\ref{fig:phase_direction} shows that the direction result is present at both phases. Under high occlusion, bidirectional Dice is 0.8967 at ED and 0.8412 at ES. The corresponding values are 0.7259 and 0.6179 for past-only context, and 0.8352 and 0.6998 for future-only context. ES is lower than ED for every allocation policy, with the largest phase gap observed for future-only context.

Table~\ref{tab:context_quantity} presents the effect of increasing the number of bidirectional context frames. Clean Dice remains within a narrow range from 0.9155 to 0.9182. The high-occlusion Dice, in contrast, increases from $0.2606\pm0.0100$ without context to $0.5614\pm0.1511$ with two context frames, $0.6674\pm0.1921$ with four, $0.8689\pm0.0224$ with eight, and $0.8949\pm0.0010$ with sixteen. Dice drop decreases from $0.6548\pm0.0107$ to $0.0233\pm0.0017$ over the same range. ASSD similarly decreases from $7.37\pm0.52$ to $1.58\pm0.01$ pixels. Increasing context from eight to sixteen frames adds 0.0259 paired Dice under high occlusion, while reducing throughput from 208.24 to 197.66 samples/s.

\begin{table*}[h]
\centering
\caption{Effect of temporal context quantity across seeds 42, 43, and 44. Context frames are allocated bidirectionally at stride 1. }
\label{tab:context_quantity}
\small
\setlength{\tabcolsep}{6pt}
\resizebox{\textwidth}{!}{
\begin{tabular}{cccccccc}
\toprule
\multirow{2}{*}{Context frames} & \multirow{2}{*}{Input frames} & \multicolumn{3}{c}{Dice} & \multirow{2}{*}{Dice drop} & \multirow{2}{*}{ASSD (px; $n$)} & \multirow{2}{*}{Samples/s} \\
\cmidrule(lr){3-5}
& & No occlusion (NO) & Mild occlusion (MO) & High occlusion (HO) & $\Delta$(HO, NO)  & & \\
\midrule
0 & 1 & $0.9155 \pm 0.0009$ & $0.7831 \pm 0.0018$ & $0.2606 \pm 0.0100$ & $0.6548 \pm 0.0107$ & $7.37 \pm 0.52$; 7652 & \textbf{$212.55 \pm 4.10$} \\
2 & 3 & $0.9161 \pm 0.0010$ & $0.8487 \pm 0.0175$ & $0.5614 \pm 0.1511$ & $0.3547 \pm 0.1501$ & $5.21 \pm 1.71$; 7626 & $210.68 \pm 1.52$ \\
4 & 5 & $0.9160 \pm 0.0006$ & $0.8715 \pm 0.0266$ & $0.6674 \pm 0.1921$ & $0.2486 \pm 0.1919$ & $3.74 \pm 1.78$; 7453 & $211.01 \pm 1.42$ \\
8 & 9 & $0.9166 \pm 0.0004$ & $0.9042 \pm 0.0040$ & $0.8689 \pm 0.0224$ & $0.0476 \pm 0.0223$ & $1.96 \pm 0.52$; 7647 & $208.24 \pm 2.10$ \\
16 & 17 & \textbf{$0.9182 \pm 0.0009$} & \textbf{$0.9118 \pm 0.0014$} & \textbf{$0.8949 \pm 0.0010$} & \textbf{$0.0233 \pm 0.0017$} & \textbf{$1.58 \pm 0.01$; 7652} & $197.66 \pm 3.20$ \\
\bottomrule
\end{tabular}
}
\end{table*}

\begin{figure}[h]
\centering
\includegraphics[width=\columnwidth]{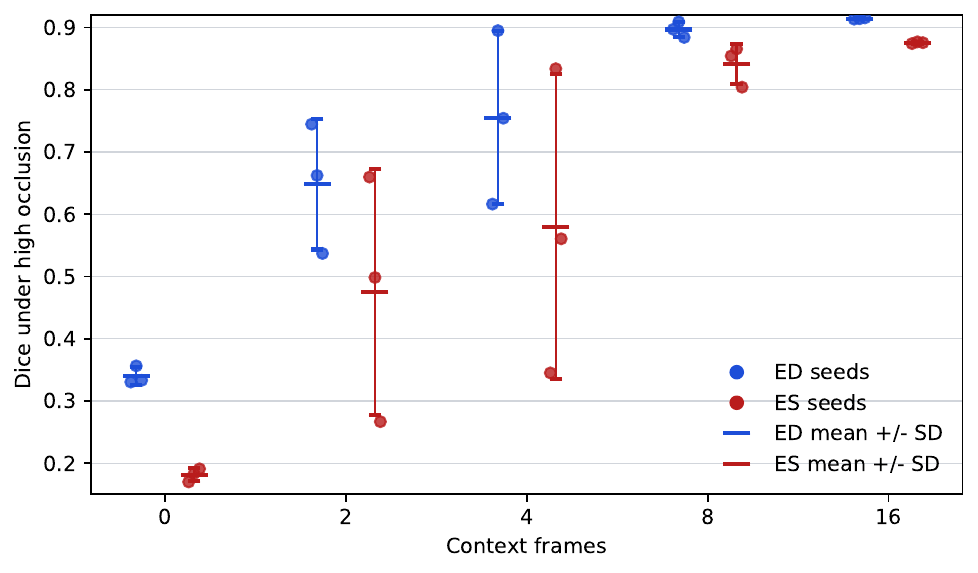}
\caption{ED and ES Dice under high target-frame occlusion as the number of contextual frames increases. Points denote seeds 42, 43, and 44; bars show mean $\pm$ standard deviation.}
\label{fig:phase_context_quantity}
\end{figure}

Fig.~\ref{fig:phase_context_quantity} shows a similar context-response pattern at both phases. With no context, high-occlusion Dice is 0.3399 at ED and 0.1814 at ES. With eight context frames, these values increase to 0.8967 and 0.8412, and with sixteen frames they reach 0.9142 and 0.8755. The ED--ES gap is markedly narrower with eight or sixteen adjacent context frames than without context.

Table~\ref{tab:sampling} compares sampling stride at the fixed eight-frame context budget. Clean Dice is similar for all stride values, ranging from 0.9166 to 0.9182. Under high occlusion, adjacent stride-one context gives $0.8689\pm0.0224$ Dice and a drop of $0.0476\pm0.0223$. Increasing stride to 2, 3, and 5 reduces high-occlusion Dice to 0.7517, 0.6456, and 0.6491, respectively. Relative to stride one, the paired Dice deficits are 0.1172 for stride two, 0.2234 for stride three, and 0.2198 for stride five. ASSD increases from 1.96 pixels at stride one to between 3.23 and 4.39 pixels for the wider-span policies.

\begin{table*}[h]
\centering
\caption{Effect of temporal sampling policy at a fixed budget of eight contextual frames across seeds 42, 43, and 44. Values are mean $\pm$ standard deviation across seeds. }
\label{tab:sampling}
\small
\setlength{\tabcolsep}{6pt}
\resizebox{\textwidth}{!}{
\begin{tabular}{cccccccc}
\toprule
\multirow{2}{*}{Stride} & \multirow{2}{*}{Max. lag} & \multicolumn{3}{c}{Dice} & \multirow{2}{*}{Dice drop} & \multirow{2}{*}{ASSD (px; $n$)} & \multirow{2}{*}{Padding (\%)} \\
\cmidrule(lr){3-5}
& & No occlusion (NO) & Mild occlusion (MO) & High occlusion (HO) & $\Delta$(HO, NO) & & \\
\midrule
1 & 4 & $0.9166 \pm 0.0004$ & \textbf{$0.9042 \pm 0.0040$} & \textbf{$0.8689 \pm 0.0224$} & \textbf{$0.0476 \pm 0.0223$} & \textbf{$1.96 \pm 0.52$; 7647} & \textbf{1.10} \\
2 & 8 & $0.9181 \pm 0.0005$ & $0.8832 \pm 0.0075$ & $0.7517 \pm 0.0392$ & $0.1663 \pm 0.0390$ & $3.23 \pm 0.21$; 7583 & 1.57 \\
3 & 12 & $0.9175 \pm 0.0008$ & $0.8591 \pm 0.0213$ & $0.6456 \pm 0.1154$ & $0.2720 \pm 0.1148$ & $4.37 \pm 0.80$; 7609 & 1.81 \\
5 & 20 & \textbf{$0.9182 \pm 0.0001$} & $0.8583 \pm 0.0106$ & $0.6491 \pm 0.0512$ & $0.2691 \pm 0.0513$ & $4.39 \pm 0.38$; 7631 & 2.61 \\
\bottomrule
\end{tabular}
}
\end{table*}

\begin{figure}[h]
\centering
\includegraphics[width=\columnwidth]{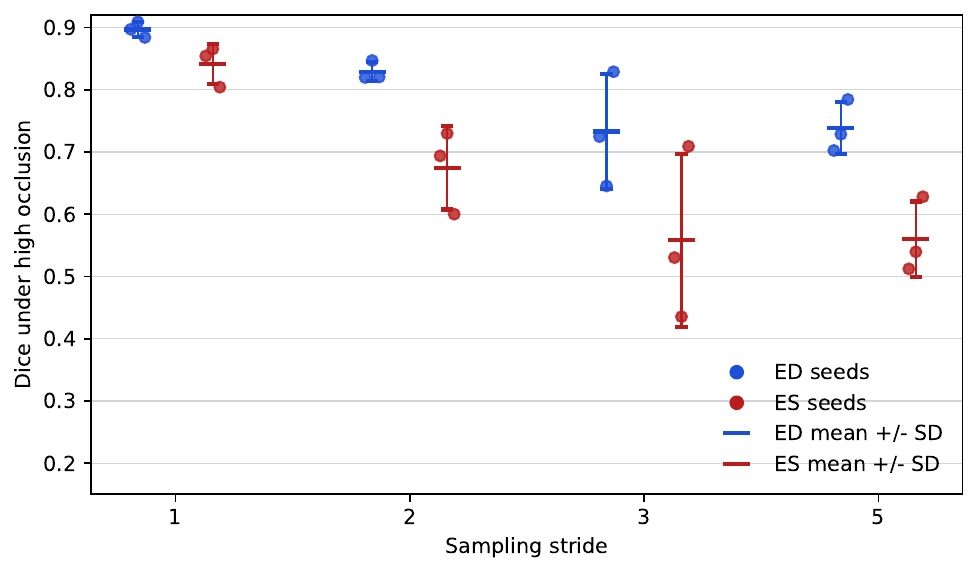}
\caption{ED and ES Dice under high target-frame occlusion for temporal sampling strides 1, 2, 3, and 5. Points denote seeds 42, 43, and 44; bars show mean $\pm$ standard deviation.}
\label{fig:phase_sampling}
\end{figure}

The phase-stratified results in Fig.~\ref{fig:phase_sampling} follow the same ordering. Stride one gives ED and ES Dice of 0.8967 and 0.8412. At stride two they decrease to 0.8290 and 0.6745, while strides three and five give approximately 0.73--0.74 at ED and 0.56 at ES. The reduction associated with sparse sampling is therefore larger at ES.

\begin{table*}[h]
\centering
\caption{Effect of temporal reasoning architecture across seeds 42, 43, and 44. Values are mean $\pm$ standard deviation across seeds. The 2.5D and sequence models use the same bidirectional nine-frame input window; the 2D model is the single-target-frame baseline.}
\label{tab:architecture}
\small
\setlength{\tabcolsep}{5pt}
\resizebox{\textwidth}{!}{%
\begin{tabular}{llccccccc}
\toprule
\multirow{2}{*}{Reasoning} & \multirow{2}{*}{Architecture} & \multirow{2}{*}{Input frames} & \multicolumn{3}{c}{Dice} & \multirow{2}{*}{Dice drop} & \multirow{2}{*}{ASSD (px; $n$)} & \multirow{2}{*}{Samples/s} \\
\cmidrule(lr){4-6}
& & & No occlusion (NO) & Mild occlusion (MO) & High occlusion (HO) & $\Delta$(HO, NO) & & \\
\midrule
2D & U-Net & 1 & $0.9155 \pm 0.0009$ & $0.7831 \pm 0.0018$ & $0.2606 \pm 0.0100$ & $0.6548 \pm 0.0107$ & $7.37 \pm 0.52$; 7652 & \textbf{$212.55 \pm 4.10$} \\
2.5D & Channel-stacked U-Net & 9 & $0.9166 \pm 0.0004$ & \textbf{$0.9042 \pm 0.0040$} & \textbf{$0.8689 \pm 0.0224$} & \textbf{$0.0476 \pm 0.0223$} & \textbf{$1.96 \pm 0.52$; 7647} & $208.24 \pm 2.10$ \\
Sequence & ConvLSTM U-Net & 9 & \textbf{$0.9191 \pm 0.0001$} & $0.8816 \pm 0.0007$ & $0.8472 \pm 0.0100$ & $0.0719 \pm 0.0100$ & $2.40 \pm 0.19$; 7656 & $27.49 \pm 11.99$ \\
\bottomrule
\end{tabular}
}
\end{table*}

\begin{figure}[h]
\centering
\includegraphics[width=\columnwidth]{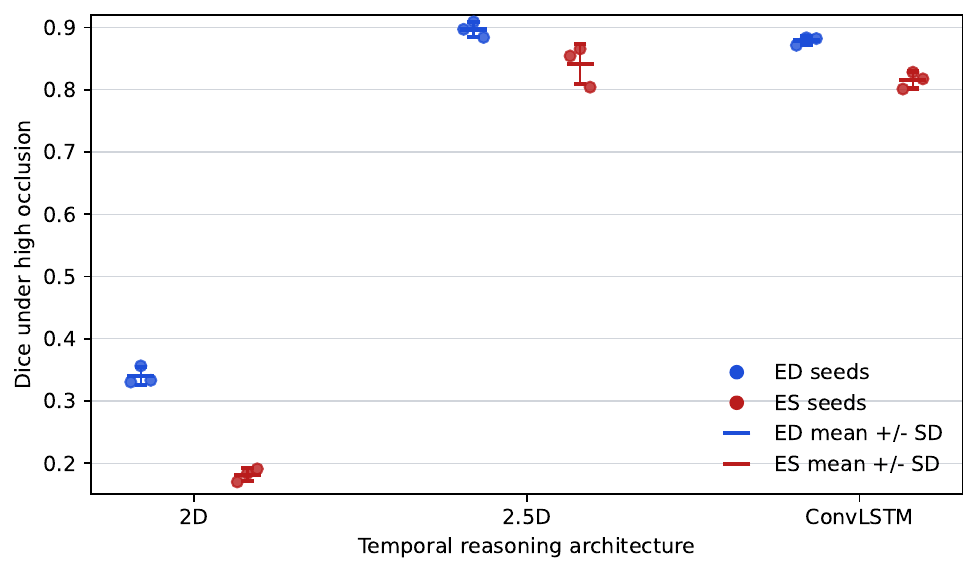}
\caption{ED and ES Dice under high target-frame occlusion across temporal reasoning architectures. Points denote seeds 42, 43, and 44; bars show mean $\pm$ standard deviation.}
\label{fig:phase_architecture}
\end{figure}

Table~\ref{tab:architecture} compares the target-only 2D U-Net, channel-stacked 2.5D U-Net, and ConvLSTM U-Net. ConvLSTM has the highest clean Dice at $0.9191\pm0.0001$. Under high occlusion, however, the 2.5D model gives the highest Dice at $0.8689\pm0.0224$, followed by ConvLSTM at $0.8472\pm0.0100$ and the 2D baseline at $0.2606\pm0.0100$. The 2.5D model has the smallest Dice drop and ASSD, while ConvLSTM is substantially slower at 27.49 samples/s compared with 208.24 samples/s for 2.5D. Fig.~\ref{fig:phase_architecture} shows that 2.5D outperforms ConvLSTM at both ED and ES under high occlusion, although the difference is larger at ES.

\begin{figure}[h]
\centering
\includegraphics[width=\columnwidth]{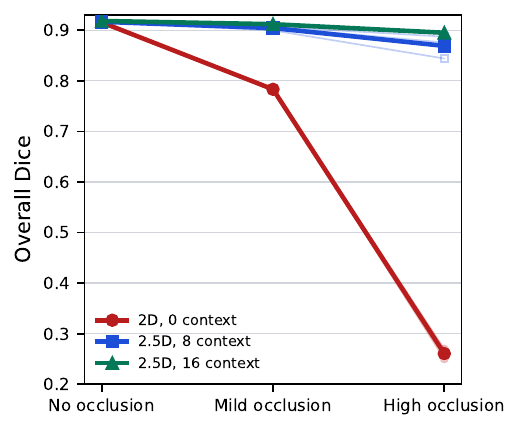}
\caption{Severity response for the single-frame 2D baseline and bidirectional 2.5D models using 8 or 16 contextual frames. Thin lines and points show seeds 42, 43, and 44; thick lines show mean values.}
\label{fig:severity_response}
\end{figure}

Fig.~\ref{fig:severity_response} compares the severity response of the 2D baseline and the bidirectional 2.5D models with eight and sixteen context frames. Their mean clean Dice values differ by less than 0.003. The 2D baseline falls to 0.7831 under mild and 0.2606 under high occlusion, whereas the eight-frame model retains 0.9042 and 0.8689, and the sixteen-frame model retains 0.9118 and 0.8949.

In all tables, values are mean $\pm$ standard deviation across seeds. Dice drop is computed per seed from no occlusion to
high occlusion. ASSD and padding frequency are for high occlusion; $n$ is the total number of finite ASSD pairs across seeds. All reported results are evaluated on the official test split.

\section{Discussion}
The experiments show that temporal context provides little apparent advantage when the annotated key frame is fully visible, but substantially changes performance when target-frame evidence is withheld. The clean Dice of the 2D baseline and the eight-frame bidirectional model differs by only 0.0011. Under high occlusion, the bidirectional model exceeds the baseline by 0.6083 paired Dice and reduces ASSD by 5.41 pixels. This supports the central interpretation that neighboring frames provide redundant anatomical evidence that is not required for an unoccluded target but can compensate when the target becomes unreliable.

Context allocation is important even when the number of input frames is fixed. The direction experiment directly shows that allocating eight context frames across both sides of the target is more effective than allocating all eight frames to either the past or the future. Future-only context also performs better than past-only context. These results support the use of bidirectional inference when a complete cine loop is available, while the past-only result quantifies the robustness available to an online causal system.

The context-quantity experiment provides the clearest robustness curve. Two contextual frames already recover 0.3007 paired Dice over the target-only baseline under high occlusion. Performance continues to increase with four and eight frames, while the gain from eight to sixteen frames is smaller at 0.0259 Dice. Sixteen frames produce the best retained Dice and ASSD, but require seventeen input frames and have lower throughput. Eight contextual frames therefore provide a practical efficiency point rather than an absolute saturation threshold: they retain most of the observed robustness benefit with approximately half the input frames of the sixteen-context model.

The stride experiment shows that a longer temporal span does not compensate for sparse sampling. At the same eight-frame budget, stride one is consistently better than strides two, three, and five. A likely explanation is that nearby frames preserve stronger anatomical correspondence with the target phase, whereas distant samples may contain larger motion and phase differences. The result therefore favours dense local temporal evidence for recovering an occluded key frame.

Architecture alone does not explain temporal robustness. ConvLSTM gives the highest clean Dice but loses more performance under high occlusion than the simpler channel-stacked 2.5D model. The 2.5D model is also considerably faster in the batch-one timing experiment. This suggests that direct access to a compact set of adjacent frames can be sufficient for redundancy-based recovery, without an explicit recurrent state.

The phase-stratified results show lower ES than ED performance for most policies under high occlusion. This difference is especially pronounced for the target-only, one-sided, and sparse-sampling configurations, while dense bidirectional context narrows the gap. The smaller ES cavity may leave less recoverable target-frame evidence after the central blackout and may be more sensitive to temporal misalignment. Bidirectional local context is therefore particularly useful at the more challenging systolic phase.

The qualitative examples are consistent with the quantitative results: the 2D model follows residual structures around the blackout, while the bidirectional model recovers a plausible LV region and concentrates Grad-CAM attribution within it. Together with the performance contrasts, this provides behavioral and visual evidence that the temporal model can recover LV structure from intact neighboring frames.

\section{Conclusion}
This study shows that temporal context can preserve LV key-frame segmentation when visual information in the target frame is removed at inference, despite all models being trained only on clean data. The strongest robustness is obtained by allocating context bidirectionally, using densely sampled adjacent frames, and increasing the context budget to eight or sixteen frames. The eight-frame bidirectional 2.5D U-Net provides a favourable practical balance between retained Dice, ASSD, input size, and throughput.

The controlled blackout protocol also defines several directions for extending this work. The centered black rectangle does not reproduce the appearance, location, or prevalence of naturally occurring ultrasound artifacts, and black fill may itself act as an out-of-distribution cue. Future experiments should therefore include blur, noise, mean-fill, spatially varying occlusion, and naturally degraded echocardiograms. External evaluation on additional datasets would establish whether the observed temporal recovery transfers beyond EchoNet-Dynamic.

The current direction comparison fixes the number of context frames, but the one-sided windows extend to eight frames from the target whereas the bidirectional window extends four frames on each side. A factorial experiment that independently controls direction and maximum lag could separate the contribution of two-sided access from that of using temporally closer frames. Similarly, stride and temporal span should be varied independently to determine whether dense sampling or short temporal distance drives the observed advantage. A larger evaluation could also stratify results by cardiac phase, cavity size, heart rate, clip length, and padding frequency.

The architecture findings motivate evaluation of additional recurrent and attention-based temporal models under the same clean-training protocol. Attribution analysis could be extended with multiple saliency methods and perturbation-based validation, since Grad-CAM depends on layer choice, normalization, and threshold. Finally, full-cycle segmentation and downstream LVEF estimation would connect robustness at annotated ED and ES frames to clinically relevant measurements. These extensions would determine how far the demonstrated zero-shot recovery under synthetic target-frame information loss translates to clinical acquisition variability.

\bibliographystyle{ACM-Reference-Format}
\bibliography{ref}

\appendix

\end{document}